\documentclass[11pt]{article}

\usepackage{amsmath,amsthm,amssymb}

\usepackage{graphicx}
\usepackage{xcolor}
\usepackage{svg}
\usepackage{tikz}
\usepackage{pgfplots}
\usetikzlibrary{positioning,calc,arrows.meta}

\usepackage{booktabs}
\usepackage{array}
\usepackage{multirow}
\usepackage{longtable}
\usepackage{makecell}
\usepackage{tabularx}
\usepackage{rotating}
\usepackage{lscape}

\usepackage{algorithm}
\usepackage{algorithmicx}
\usepackage{algcompatible}
\usepackage{algpseudocode}

\usepackage{fancyhdr}
\usepackage{enumerate}
\usepackage{relsize}
\usepackage{setspace}
\usepackage{caption}
\usepackage{subcaption}
\usepackage{authblk}
\usepackage{totcount}
\usepackage[titletoc]{appendix}

\usepackage[
    top    = 0.75in,
    bottom = 1.22in,
    left   = 1in,
    right  = 1in
]{geometry}

\usepackage[authoryear,round]{natbib}
\usepackage[breaklinks]{hyperref}

\newcolumntype{L}[1]{>{\raggedright\arraybackslash}p{#1}}
\newcolumntype{C}[1]{>{\centering\arraybackslash}m{#1}}

\title{Vibe Trading Agent OS: A Dual-Engine Harness Enabling Traditional Investors to Build Trustworthy and Usable Quantitative Strategies}

\author[1]{Dongnuan Tian\thanks{These authors contributed equally to this work and share first authorship.}}
\author[2]{Hongtao Wang\protect\footnotemark[1]}

\author[1]{Wenjun Tang}
\author[2]{Yong Lei}
\author[1]{Yangfan Liu}
\author[1]{Zheng Liu}
\author[1]{Liyuan Sun}
\author[1]{Xiang Wang}
\author[1]{Sicong Liu}
\author[1]{Yangyang Zhang}

\author[1]{Shuanghong Li\thanks{Corresponding author.
Email: \texttt{lish58318@gildata.com}.}}

\affil[1]{Gildata GAOS Team\\
Shanghai Hundsun JuYuan Data Service Co., Ltd.}

\affil[2]{Sinolink Securities Co., Ltd.}

\date{}

\begin{document}
\pagenumbering{arabic}
\onehalfspacing

\pagestyle{fancy}
\fancyhf{}
\rhead{\thepage}

\lhead{\footnotesize Tian et al. \textit{Vibe Trading Agent OS: A Dual-Engine Harness for Trustworthy Quantitative Strategies}}

\fancypagestyle{firstpage}{
    \fancyhf{}
    \fancyfoot[C]{\thepage}
    \renewcommand{\headrulewidth}{0pt}
    \renewcommand{\footrulewidth}{0pt}
}

\setlength{\footskip}{30pt}

\maketitle
\thispagestyle{firstpage}

\vspace{-6mm}
\hrule
\vspace{6mm}

\noindent{\Large\textbf{Abstract}}\par
\vspace{2mm}

\begin{spacing}{1.15}
\noindent
The emergence of large language models (LLMs) and AI agents has enabled investors to develop quantitative trading strategies through natural-language interaction, a practice referred to as Vibe Trading. An important challenge is that the uncertainties introduced by LLMs into strategy formulation, financial computation and execution give rise to risks distinct from those inherent in financial markets. In this paper we propose Vibe-Trading GAOS, a dual-engine architecture that separates probabilistic reasoning from deterministic financial computation and execution through explicit privilege boundaries. The probabilistic reasoning engine translates investment intentions into structured strategy specifications, subject to verification and investor confirmation. The deterministic computation engine conducts quantitative research through controlled interactions with the financial data and computational tools of the Gildata Agent Operating System (GAOS), linking research outputs to their computational provenance. The framework integrates factor refinement, modular strategy construction and persistent research memory with multidimensional strategy evaluation to examine financial viability under varying market conditions and investment scales. The architecture further incorporates investor review and shadow testing to assess the readiness of strategies for trading, with live execution subject to explicit investor authorisation and applicable risk limits. Experimental results show that all nine end-to-end trials produced research outputs, with seven meeting the scored criteria. Behavioural verification detected all eight financial-logic errors missed by static checks, while all 23 computational-boundary tests passed and deterministic replay reproduced the eight output families across the selected strategies. The source code is available at
\url{https://github.com/openGildata/Vibe-Trading-GAOS}.\\

\vspace{3mm}
\end{spacing}

\hrule

\newpage

\section{Introduction}
\label{sec:introduction}

Financial investment has long been shaped by advances in the methods through which information is transformed into investment decisions. From statistical modelling to machine learning, successive developments in quantitative finance have expanded the capacity to identify investment opportunities, construct trading strategies and manage portfolio risk \citep{A02}. Yet the ability to formulate an investment idea and the ability to implement it remain distinct. The latter requires specialised expertise in financial markets, quantitative methods and programming. The emergence of large language models (LLMs) and AI agents is beginning to alter this distinction by enabling the computational implementation of investment ideas through natural-language interaction.

\begin{figure}[htbp]
    \centering
    \includegraphics[width=0.98\textwidth]{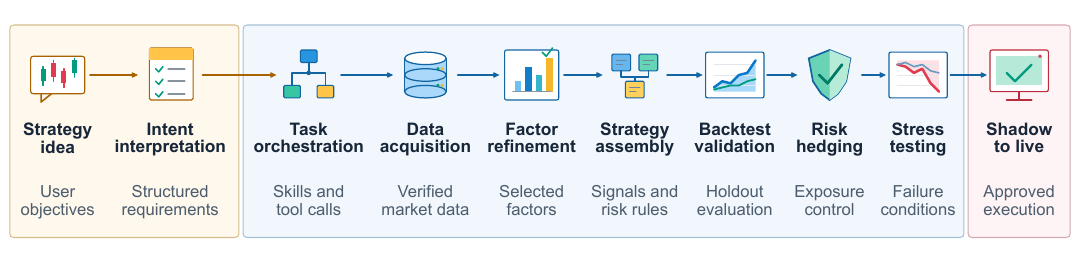}
    \caption{General workflow of Vibe Trading, from natural-language investment intentions to quantitative strategy development, validation and execution.}
    \label{fig:general_vibe_trading_workflow}
\end{figure}

This change in the division of labour between humans and AI has a parallel in software engineering, where users can describe what a program should do in natural language and delegate the writing of code to AI, a practice referred to as \textit{Vibe Coding} \citep{B01}. Its financial counterpart was formally introduced as \textit{Vibe Trading} by \citet{D01}, who developed an agent-native environment for financial research and trading. In this paper we propose a general workflow, the main components of which are shown in Figure~\ref{fig:general_vibe_trading_workflow}. An investment idea expressed in natural language is first translated into research requirements and computational tasks. AI agents then coordinate the relevant quantitative procedures, from data acquisition and factor refinement to strategy construction, backtesting and risk analysis. The resulting strategies may undergo further validation and, subject to authorisation, proceed to live trading.

Much of the appeal of Vibe Trading lies in the freedom it affords investors to express what they wish to achieve without specifying how it should be achieved. This freedom, however, leaves a number of decisions to the system. An investment idea expressed in a single sentence may admit several computational interpretations, differing in their choice of data, signal definitions, portfolio construction and execution conditions. The probabilistic nature of LLMs introduces further uncertainty into this process, as neither the plausibility of a generated specification nor the successful execution of its code establishes its financial correctness. Recognising the limitations of direct code generation, \citet{B15} introduced a domain-specific language (DSL) to constrain the translation of natural-language instructions into trading strategies. In Vibe Trading, however, the problem extends beyond the generation of executable code. A strategy may be correctly implemented but evaluated under invalid financial assumptions; even a valid evaluation does not establish the authority to commit capital. These are risks arising from the operation of the system, distinct from the uncertainty inherent in financial markets. Their detection may require precisely the technical expertise that Vibe Trading seeks to make less necessary.

The distinction between investment risk and system-induced risk has important implications for the design of Vibe Trading. Improving the reasoning capabilities of LLMs, say through the use of a DSL, may enhance the quality of investment hypotheses and strategy specifications, but does not in itself establish the validity of the financial operations that follow. Prompt engineering can instruct an agent to observe a constraint, but cannot substitute for a mechanism that enforces it. An instruction to avoid look-ahead bias, for instance, does not restrict access to future information, hence the need for mechanisms such as PIT-Guard \citep{D04}, which embodies the longstanding principle of controlling information leakage in quantitative finance \citep{D03}. Similarly, an instruction to report accurate returns does not establish their computational provenance, a problem we address in this paper through the use of Trace IDs. Recent developments in agent-native trading environments and structured agent harnesses \citep{D01,C16} have accordingly incorporated evidence verification and explicit execution policies. The question is therefore not merely how to improve the reliability of LLM reasoning, but how to determine the boundaries within which such reasoning is permitted to influence financial operations.

In this paper, we investigate privilege separation between probabilistic reasoning and deterministic financial computation and execution as a core architectural principle for Vibe Trading, with a view to reconciling expressive freedom and computational rigour. A related architectural principle is articulated in the Decision Intelligence Runtime (DIR) proposed by \citet{D05}, which distinguishes an agent's capacity to reason from its authority to act. We develop this principle within the wider context of quantitative investment, proposing a framework referred to as \textit{Vibe-Trading GAOS}, with GAOS (Gildata Agent Operating System) providing the underlying financial data and computational infrastructure. The main contributions of this paper are twofold:

\begin{itemize}
    \item \textbf{A dual-engine architecture for trustworthy Vibe Trading.}
    We propose an architecture that separates probabilistic reasoning from deterministic financial computation and execution through explicit privilege boundaries and structured strategy specifications. Verification procedures, computational provenance through Trace IDs and investor authorisation govern the transition from investment intentions to financial actions.

    \item \textbf{An integrated framework for strategy development and evaluation.}
    We integrate factor refinement, modular strategy construction and persistent research memory with multidimensional strategy evaluation. By examining historical performance, risk exposure, hedging effectiveness and investment capacity, the framework assesses the financial viability of strategies under varying market conditions and investment scales.\\
\end{itemize}



\section{Vibe-Trading GAOS}
\label{sec:vibe_trading_gaos}

\begin{figure}[htbp]
    \centering
    \includegraphics[width=0.98\textwidth]
    {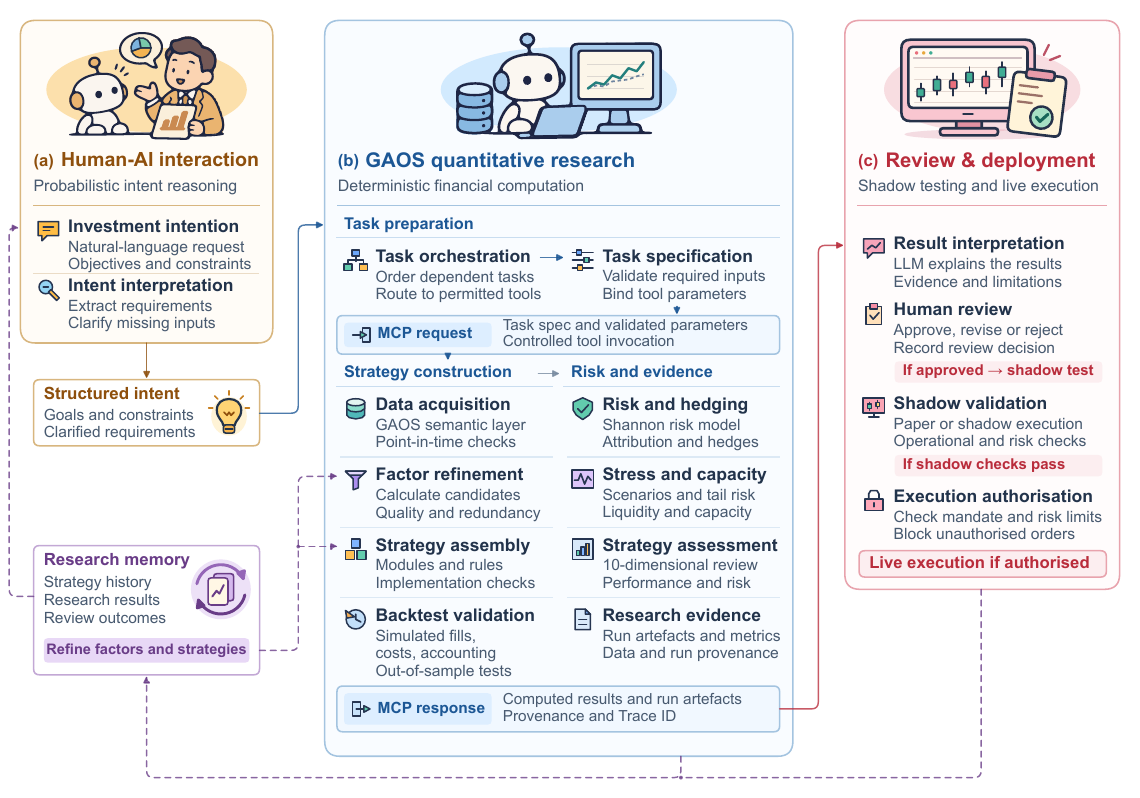}
    \caption{The dual-engine architecture of Vibe-Trading GAOS: (a) probabilistic reasoning for strategy formulation; (b) deterministic computation for quantitative research; and (c) strategy review and deployment.}
    \label{fig:vibe_trading_gaos}
\end{figure}

Figure~\ref{fig:vibe_trading_gaos} shows the architecture of Vibe-Trading GAOS, through which an investment intention expressed in natural language is translated into trading decisions. We begin by establishing the mathematical setting in Section~\ref{sec:preliminary_formulation}, before describing the operation of the probabilistic reasoning and deterministic computation engines (corresponding to parts (a) and (b) of Figure~\ref{fig:vibe_trading_gaos}) in Sections~\ref{sec:probabilistic_reasoning} and~\ref{sec:deterministic_computation}, respectively. The procedures governing strategy review and deployment are subsequently examined in Section~\ref{sec:review_deployment}, corresponding to part (c) of the figure.

\subsection{Preliminary formulation}
\label{sec:preliminary_formulation}

The investment environment is characterised by a tuple
\begin{equation}
    \mathcal{E}=(\mathcal{T},\mathcal{M},
    \mathcal{F},\mathcal{S}),
    \label{eq_environment}
\end{equation}
where $\mathcal{T}=\{1,\ldots,T\}$ denotes the discrete set of trading decision epochs and $\mathcal{M}$ the market state space, comprising both aggregate market conditions and individual asset characteristics. The associated investment universe, denoted by $\mathcal{U}$, is a set of up to $N$ tradable assets (instruments), where $N$ denotes the maximum number of assets in the market. The composition of $\mathcal{U}$ may vary over time. Let $\mathcal{I}=(\mathcal{I}_t)_{t\in\mathcal{T}}$ represent the evolution of financial information (e.g., open, high, low, close and volume), with $\mathcal{I}_t$ denoting the information available at decision epoch $t$. We use $\mathcal{F}$ to denote the factor library and $\mathcal{S}$ the repository of investment strategies, both of which may be updated over time in light of the financial viability of their contents. For a given investment intention $u$, where appropriate, let $\theta$ denote its corresponding strategy; $\theta$ need not belong to $\mathcal{S}$.


\subsection{Probabilistic reasoning engine}
\label{sec:probabilistic_reasoning}

In practice, an investment intention may become progressively more explicit through successive interactions between the investor and AI agents, such that the same initial intention may give rise to different courses of action. We thus introduce a \textit{probabilistic reasoning engine} (part (a) of Figure~\ref{fig:vibe_trading_gaos}) to process general investment intentions. We build on the application of domain-specific languages (DSLs) to trading strategies by \citet{B15} and extend it within Vibe-Trading GAOS. The engine begins by classifying investment intentions into two categories according to their objectives: (i) information retrieval (e.g., financial news and stock selection), for which requests are dispatched directly to the relevant tools, and (ii) strategy research and evaluation (e.g., backtesting), for which a strategy is drafted, normalised and verified before being submitted for investor confirmation. Let $a$ denote the classified objective of $u$. For intentions falling into the latter category, successful strategy formulation is represented as
\begin{equation}
    A_R(u,\mathcal{M},\mathcal{F},\mathcal{S})
    \xrightarrow{P_R}
    \theta,
    \label{eq:policy_to_strategy}
\end{equation}
where $A_R$ denotes the reasoning agent and $P_R$ its policy for formulating a strategy from $u$, given the market state space $\mathcal{M}$, the factor library $\mathcal{F}$ and the strategy repository $\mathcal{S}$. A strategy formulated during research comprises four components, namely stock selection $s$, trading rules $r$, execution and costs $e$, and simulation assumptions $h$, as inferred from the investment intention. Let $\tilde{\theta}=(s,r,e,h)$ denote the draft of $\theta$ prior to investor confirmation, represented according to a common strategy contract (StrategySpec) that specifies its admissible structure and required fields. In formulating $\tilde{\theta}$, $A_R$ may incorporate factors from $\mathcal{F}$ and reuse or adapt existing strategies in $\mathcal{S}$ according to $u$. Given the variety of ways in which an investor may express a strategy, it is desirable to accommodate trading conditions specified both directly in terms of the investment universe $\mathcal{U}$ and financial information $\mathcal{I}$, and indirectly through commonly used financial indicators (e.g., MACD and RSI). Individual trading rules are mapped to predefined DSL representations where applicable, or constructed from compositions of numerical and Boolean expressions. For stock selection based on time-dependent criteria, we introduce a mode referred to as \textit{GAOS-selection}, whereby a structured selection template, when available, is established at the initial selection epoch and reused at subsequent epochs by adjusting its temporal parameters. The DSL representation and its associated specification requirements are detailed in Appendix~\ref{app:dsl}.

The resulting draft is normalised to address structural inconsistencies and discrepancies with the investment intention. Let $\varepsilon$ denote the set of discrepancies identified in examining the contractual validity of $\tilde{\theta}$ and the consistency of its selection criteria and trading rules with $u$. In particular, the verification procedures examine whether the ranking criteria, multi-stage selection requirements and trading conditions specified by the investor have been preserved. In cases where $\varepsilon\neq\varnothing$, we allow up to $K$ rounds of automatic revision and subsequent examination of $\tilde{\theta}$ ($K=2$ in our implementation). Parameters and assumptions not specified in $u$ are supplemented where appropriate and disclosed to the investor, along with any unresolved discrepancies. Upon investor confirmation and successful validation, $\tilde{\theta}$ becomes the strategy $\theta$. The policy $P_R$ is summarised in Algorithm~\ref{alg:reasoning_engine}, with further details of the normalisation, verification and revision procedures provided in Appendix~\ref{app:reasoning_verification}.

\begin{algorithm}[htbp]
\caption{Probabilistic reasoning engine policy $P_R$}
\label{alg:reasoning_engine}
\begin{algorithmic}[1]

\Require Investment intention $u$, market state space $\mathcal{M}$, investment universe $\mathcal{U}$, factor library $\mathcal{F}$, strategy repository $\mathcal{S}$, maximum number of revision rounds $K$

\State $a\gets$ \Call{ClassifyIntent}{$u$}

\If{$a$ does not require strategy formulation}
    \State \Return \Call{Dispatch}{$a,u$}
\EndIf

\State $(s,r,e,h)\gets$
    \Call{DraftStrategy}{$u,\mathcal{M},\mathcal{F},\mathcal{S}$}

\For{$k=0,\ldots,K$}

    \If{$s$ specifies a fixed stock pool}
        \State $s\gets$
            \Call{FixedSelection}{$s,u,\mathcal{U}$}
    \Else
        \State $s\gets$
            \Call{GAOSSelection}{$s,u,\mathcal{U}$}
    \EndIf

    \ForAll{trading rules $c$ in $r$}
        \If{$c$ matches a predefined rule}
            \State Replace $c$ in $r$ by
                \Call{MapRule}{$c$}
        \Else
            \State Replace $c$ in $r$ by
                \Call{ComposeExpression}{$c$}
        \EndIf
    \EndFor

    \State $(s,r,e,h)\gets$
        \Call{Normalise}{$s,r,e,h,u,\mathcal{F}$}

    \State $\tilde{\theta}\gets(s,r,e,h)$

    \State $\varepsilon\gets$
        \Call{CheckContract}{$\tilde{\theta},u$}

    \State $\varepsilon\gets\varepsilon\cup$
        \Call{CheckSelection}{$s,e,u$}

    \State $\varepsilon\gets\varepsilon\cup$
        \Call{CheckTradingRules}{$r,u$}

    \If{$\varepsilon=\varnothing$ or $k=K$}
        \State \textbf{break}
    \EndIf

    \State $(s,r,e,h)\gets$
        \Call{ReviseStrategy}{$u,\tilde{\theta},\varepsilon$}

\EndFor

\State $\tilde{\theta}\gets$
    \Call{CompleteDefaults}{$\tilde{\theta}$}

\State \Call{PresentForReview}{$\tilde{\theta},u,\varepsilon$}

\If{\Call{ConfirmAndValidate}{$\tilde{\theta}$}}
    \State $\theta\gets\tilde{\theta}$
    \State \Return $\theta$
\Else
    \State \Return $\tilde{\theta}$
    \Comment{Further interaction required}
\EndIf

\end{algorithmic}
\end{algorithm}

\subsection{Deterministic computation engine}
\label{sec:deterministic_computation}

Next, the structured $\theta$ obtained in Section~\ref{sec:probabilistic_reasoning} is processed within the GAOS quantitative research environment. This region is dominated by a \textit{deterministic computation engine}, designed to isolate financial computations from the uncertainties introduced by LLMs and to accumulate reusable knowledge in the form of factors and investment strategies. As a core component of our dual-engine architecture, it operates on the financial data assets and mathematical computation tools of GAOS through controlled interactions with LLMs. Given $\theta$, the computational procedures are represented as
\begin{equation}
    A_C(\theta,\mathcal{U},\mathcal{I},\mathcal{F})
    \xrightarrow{P_C}
    (\mathcal{R}_{\theta},\mathcal{V}_{\theta}),
    \label{eq:policy_to_computation}
\end{equation}
where $A_C$ denotes the computation agent and $P_C$ its policy for conducting quantitative research on $\theta$ with respect to the investment universe $\mathcal{U}$, financial information $\mathcal{I}$ and factor library $\mathcal{F}$. We use $\mathcal{R}_{\theta}$ to denote the resulting quantitative research outputs and $\mathcal{V}_{\theta}$ their associated verification and provenance records. The engine operates according to $P_C$ as follows.

As shown in part (b) of Figure~\ref{fig:vibe_trading_gaos}, the strategy $\theta=(s,r,e,h)$ is first decomposed into a set of subtasks $\mathcal{Q}$ according to its four components. These subtasks are orchestrated according to their computational dependencies and assigned to permitted tools, before being specified and verified in accordance with standard schemas. The resulting tasks are then delivered to the GAOS-powered computation engine through \textit{GAOS-MCP}, our implementation of the Model Context Protocol (MCP), which facilitates controlled tool invocation and enables LLMs to retrieve real-time financial data beyond their inherent factual recall capabilities, as demonstrated by \citet{C17} in one of the early studies on MCP-based financial data acquisition. 
Let $\mathcal{D}_{\theta}$ denote the financial data acquired for research on $\theta$, subject to point-in-time (PIT) checks to ensure that trading decisions at each epoch $t$ are based only on information available in $\mathcal{I}_t$. During factor refinement, the predictive power, temporal stability and redundancy of factors are examined through quantitative measures (e.g., information coefficient (IC), IC stability and inter-factor correlation). Let $\pi_{\theta}$ denote the executable implementation of $\theta$, assembled from its specified selection criteria, trading rules and the resulting set of factors $\mathcal{F}_{\theta}$. Upon successful verification of its consistency with $\theta$, $\pi_{\theta}$ is backtested in accordance with the execution and simulation requirements specified by $e$ and $h$.

Of interest in the assessment of $\theta$ is not merely its historical investment performance but also its financial viability under varying market conditions and investment scales. The engine thus employs a multi-factor risk model embedded in GAOS, referred to as \textit{GAOS-Shannon}, which identifies the underlying sources of portfolio risk and investment returns and facilitates hedging. Further examinations of market stress and investment capacity are conducted to identify potential limitations of $\theta$. These computations contribute to a multidimensional assessment framework, referred to as \textit{GAOS-Simons}, which extends conventional performance evaluation to examine strategy viability from market, capital flow, strategy, risk, execution and organisational perspectives. The resulting quantitative research outputs $\mathcal{R}_{\theta}$ and their associated verification and provenance records $\mathcal{V}_{\theta}$ are returned through GAOS-MCP with their corresponding Trace IDs, facilitating subsequent investor review and the accumulation of reusable knowledge in $\mathcal{F}$ and $\mathcal{S}$. The policy $P_C$ is summarised in Algorithm~\ref{alg:computation_engine}, where the execution of each subtask is subject to its specification requirements and the associated verification procedures.

\begin{algorithm}[htbp]
\caption{Deterministic computation engine policy $P_C$}
\label{alg:computation_engine}
\begin{algorithmic}[1]

\Require Confirmed strategy $\theta=(s,r,e,h)$, 
investment universe $\mathcal{U}$, financial information 
$\mathcal{I}$, factor library $\mathcal{F}$

\State $\mathcal{R}_{\theta}\gets\varnothing$,
       $\mathcal{V}_{\theta}\gets\varnothing$

\State $\mathcal{Q}\gets$
    \Call{DecomposeStrategy}{$\theta$}

\State $\mathcal{Q}\gets$
    \Call{OrchestrateTasks}{$\mathcal{Q}$}

\State $\mathcal{Q}\gets$
    \Call{SpecifyTasks}{$\mathcal{Q}$}

\State $\mathcal{D}_{\theta}\gets$
    \Call{ExecuteTasks}{Data acquisition,
        $\theta,\mathcal{U},\mathcal{I}$}

\State $\mathcal{F}_{\theta}\gets$
    \Call{ExecuteTasks}{Factor refinement,
        $\theta,\mathcal{F},\mathcal{D}_{\theta}$}

\State $\pi_{\theta}\gets$
    \Call{ExecuteTasks}{Strategy assembly,
        $s,r,\mathcal{F}_{\theta}$}

\State $b_{\theta}\gets$
    \Call{ExecuteTasks}{Backtesting,
        $\pi_{\theta},\mathcal{D}_{\theta},e,h$}

\State $\rho_{\theta}\gets$
    \Call{ExecuteTasks}{GAOS-Shannon,
        $b_{\theta},\mathcal{D}_{\theta}$}

\State $\xi_{\theta}\gets$
    \Call{ExecuteTasks}{Stress and capacity analysis,
        $b_{\theta},\rho_{\theta},\mathcal{D}_{\theta}$}

\State $\gamma_{\theta}\gets$
    \Call{ExecuteTasks}{GAOS-Simons,
        $\mathcal{F}_{\theta},b_{\theta},
        \rho_{\theta},\xi_{\theta},\mathcal{D}_{\theta}$}

\State \Return $(\mathcal{R}_{\theta},
    \mathcal{V}_{\theta})$ through GAOS-MCP

\Statex

\Function{ExecuteTasks}{$z,x$}
    \Comment{Task category and associated inputs}

    \ForAll{$q\in\mathcal{Q}$ associated with $z$
        in dependency order}

        \State $q\gets$ 
            \Call{BindInputs}{$q,x,\mathcal{R}_{\theta}$}

        \State $v_q\gets$
            \Call{ValidateTask}{$q$}

        \State $\mathcal{V}_{\theta}\gets
            \mathcal{V}_{\theta}\cup\{v_q\}$

        \If{$v_q$ indicates failure}
            \State \textbf{terminate} $P_C$ and return
                $(\mathcal{R}_{\theta},\mathcal{V}_{\theta})$
        \EndIf

        \State $(y_q,v_q)\gets$
            \Call{InvokeGAOSMCP}{$q$}

        \State $v_q\gets$
            \Call{ValidateResult}{$q,y_q,v_q$}

        \If{$q$ concerns decision-time information}
            \State $v_q\gets$
                \Call{VerifyPIT}{$q,y_q,\mathcal{I},v_q$}
        \EndIf

        \If{$q$ produces the executable implementation}
            \State $v_q\gets$
                \Call{VerifyImplementation}{$y_q,\theta,v_q$}
        \EndIf

        \State $v_q\gets$
            \Call{RecordProvenance}{$q,y_q,v_q$}
            \Comment{Including Trace IDs}

        \State $\mathcal{V}_{\theta}\gets
            \mathcal{V}_{\theta}\cup\{v_q\}$

        \If{$v_q$ indicates failure}
            \State \textbf{terminate} $P_C$ and return
                $(\mathcal{R}_{\theta},\mathcal{V}_{\theta})$
        \EndIf

        \State $\mathcal{R}_{\theta}\gets
            \mathcal{R}_{\theta}\cup\{(q,y_q)\}$

    \EndFor

    \State \Return
        \Call{CollectResults}{$z,\mathcal{R}_{\theta}$}

\EndFunction

\end{algorithmic}
\end{algorithm}

\subsection{Strategy review and deployment}
\label{sec:review_deployment}

Finally, the research results from part (b) fall to be analysed and serve as a reference for trading according to $\theta$. In part (c) of Figure~\ref{fig:vibe_trading_gaos}, the outputs $\mathcal{R}_{\theta}$ are presented to the investor for review following their interpretation by LLMs, with records $\mathcal{V}_{\theta}$, if necessary, investigated through the corresponding Trace IDs. As a further source of reference, we adopt the mechanism of a \textit{shadow account}, introduced by \citet{D01}, through which the trading behaviour of the investor is inferred from their historical brokerage trading records, denoted by $\mathcal{B}$. Both sources inform the investor's decisions regarding the live deployment of $\theta$. Upon successful completion of the quantitative research procedures, strategy review and deployment are governed as follows: 

\begin{equation}
    A_D(u,\theta,\pi_{\theta},\mathcal{R}_{\theta},
    \mathcal{V}_{\theta},\mathcal{B},\mathcal{I})
    \xrightarrow{P_D}
    (d_{\theta},\mathcal{O}_{\theta}^{\mathrm{live}}),
    \label{eq:policy_to_deployment}
\end{equation}
where $A_D$ denotes the review and deployment agent and $P_D$, detailed in Algorithm~\ref{alg:review_deployment}, its policy for assisting the investor in reviewing $\theta$ and governing its subsequent deployment. We use $d_{\theta}$ to denote the investor's review decision and $\mathcal{O}_{\theta}^{\mathrm{live}}$ the set of orders authorised for live submission, which may be empty.

In light of the information presented, the investor may approve, revise or reject $\theta$. A decision to revise may lead to further refinement of $u$ in accordance with the investor's feedback $f_{\theta}$, initiating another iteration under $P_R$ and $P_C$ (Algorithms~\ref{alg:reasoning_engine} and~\ref{alg:computation_engine}, respectively). The findings and decisions from successive iterations are retained in the \textit{research memory}, informing subsequent research and updates to $\mathcal{F}$ and $\mathcal{S}$. For an approved strategy intended for deployment, $\pi_{\theta}$ undergoes shadow testing to examine its operational behaviour and risk exposures under evolving market conditions without committing actual capital. Even after approval of $\theta$ and successful shadow validation, live execution requires an explicit trading mandate from the investor. At each decision epoch $t$, let $\mathcal{O}_{\theta,t}$ denote the set of orders generated in accordance with $\pi_{\theta}$. Individual orders are examined against the applicable mandate, current account conditions and risk limits, with only those satisfying the execution 
requirements admitted to $\mathcal{O}_{\theta}^{\mathrm{live}}$.\\

\begin{algorithm}[htbp]
\caption{Review and deployment agent policy $P_D$}
\label{alg:review_deployment}
\begin{algorithmic}[1]

\Require Investment intention $u$, confirmed strategy 
$\theta$, executable implementation $\pi_{\theta}$, 
research outputs $\mathcal{R}_{\theta}$, verification 
and provenance records $\mathcal{V}_{\theta}$, 
brokerage trading records $\mathcal{B}$, 
financial information $\mathcal{I}$

\State $\mathcal{O}_{\theta}^{\mathrm{live}}
    \gets\varnothing$

\State $\ell_{\theta}\gets$
    \Call{InterpretResults}
    {$\mathcal{R}_{\theta},\mathcal{V}_{\theta}$}

\If{further evidence is required}
    \State $\ell_{\theta}\gets$
        \Call{RefineInterpretation}
        {$\ell_{\theta},\mathcal{V}_{\theta}$}
        \Comment{Through Trace IDs}
\EndIf

\State $\beta\gets\varnothing$

\If{$\mathcal{B}\neq\varnothing$}
    \State $\beta\gets$
        \Call{ShadowAccount}{$\mathcal{B}$}
\EndIf

\State $(d_{\theta},f_{\theta})\gets$
    \Call{InvestorReview}{$\theta,\ell_{\theta},\beta$}

\State \Call{RecordResearchMemory}
    {$\theta,\mathcal{R}_{\theta},
    \mathcal{V}_{\theta},d_{\theta},f_{\theta}$}

\If{$d_{\theta}=\text{revision}$}
    \State $u'\gets$
        \Call{RefineIntention}
        {$u,\theta,\ell_{\theta},\beta,f_{\theta}$}
    \State Dispatch $u'$ to the reasoning agent under $P_R$
\EndIf

\If{$d_{\theta}\neq\text{approval}$ or deployment is not requested}
    \State \Return
        $(d_{\theta},\mathcal{O}_{\theta}^{\mathrm{live}})$
\EndIf

\If{\textbf{not} \Call{CheckResearchValidity}
    {$\pi_{\theta},\mathcal{R}_{\theta},\mathcal{V}_{\theta}$}}
    \State \Return
        $(d_{\theta},\mathcal{O}_{\theta}^{\mathrm{live}})$
\EndIf

\State $v^{\mathrm{sh}}_{\theta}\gets$
    \Call{ShadowValidation}{$\pi_{\theta}$}

\State \Call{RecordEvidence}
    {$\theta,v^{\mathrm{sh}}_{\theta}$}

\If{\textbf{not}
    \Call{PassShadowChecks}{$v^{\mathrm{sh}}_{\theta}$}}
    \State \Return
        $(d_{\theta},\mathcal{O}_{\theta}^{\mathrm{live}})$
\EndIf

\State $\mu\gets$
    \Call{ObtainTradingMandate}{$\theta$}

\If{$\mu$ is not valid}
    \State \Return
        $(d_{\theta},\mathcal{O}_{\theta}^{\mathrm{live}})$
\EndIf

\ForAll{decision epochs $t$ during deployment}

    \State $c_t\gets$
        \Call{GetExecutionContext}{}

    \State $\mathcal{O}_{\theta,t}\gets$
        \Call{GenerateOrders}
        {$\pi_{\theta},\mathcal{I}_t,c_t$}

    \ForAll{$o\in\mathcal{O}_{\theta,t}$}

        \State $(\mathit{admitted},v_o^{\mathrm{auth}})\gets$
            \Call{CheckOrderAuthorisation}{$o,\mu,c_t$}

        \If{$\mathit{admitted}$}
            \State $\mathcal{O}_{\theta}^{\mathrm{live}}
                \gets
                \mathcal{O}_{\theta}^{\mathrm{live}}
                \cup\{o\}$
        \EndIf

        \State \Call{RecordOrderDecision}
            {$o,\theta,t,v_o^{\mathrm{auth}}$}
            \Comment{Including Trace IDs}

    \EndFor

\EndFor

\State \Return
    $(d_{\theta},\mathcal{O}_{\theta}^{\mathrm{live}})$

\end{algorithmic}
\end{algorithm}
\providecommand{\gaossectionbreak}{}
\section{Experiments}
\label{sec:experiments}

\begin{figure}[htbp]
\centering
\includegraphics[width=.98\linewidth]{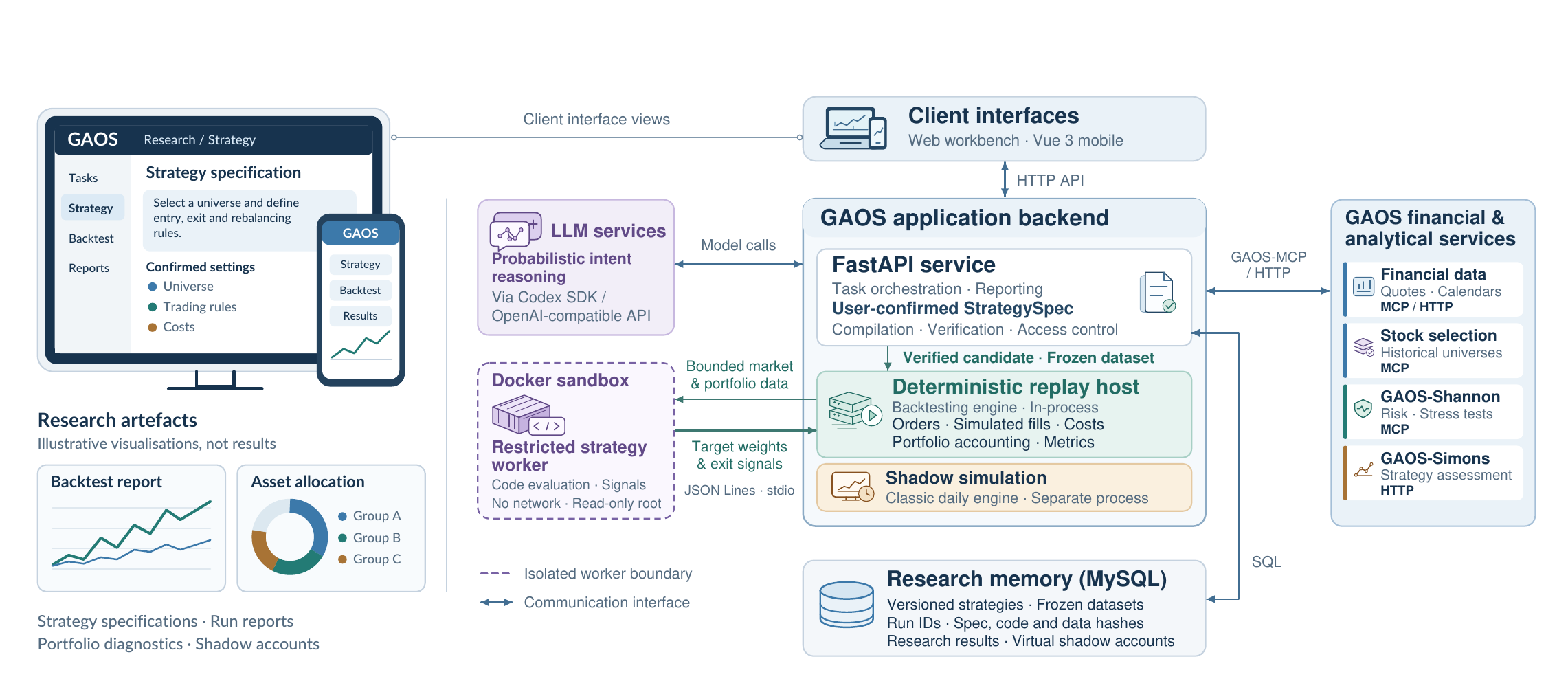}
\caption{The system implementation of Vibe-Trading GAOS, showing its application components, service interfaces, execution boundaries and persistent research storage.}
\label{fig:gaos_system_implementation}
\end{figure}

In this section we evaluate Vibe-Trading GAOS using the system implementation shown in Figure~\ref{fig:gaos_system_implementation}, guided by the following research questions. \textbf{RQ1:} Can investment intentions be successfully translated into executable strategies and corresponding research outputs? \textbf{RQ2:} To what extent do our verification procedures ensure consistency between strategy specifications and their implementations? \textbf{RQ3:} Are the computational boundaries of our dual-engine architecture maintained during its operation? \textbf{RQ4:} What can be learned from examining the research outcomes at different stages of strategy development?

\subsection{Experimental design}
\label{subsec:experimental_design}

The evaluation combines end-to-end trials with controlled tests of strategy verification and computational integrity. The end-to-end trials address RQ1; candidate verification addresses RQ2; computational-boundary tests and deterministic replay address RQ3; and financial assessment addresses RQ4. The five experimental components, their corresponding research questions and evaluation scales are summarised in Table~\ref{tab:experimental_design}. The end-to-end evaluation uses three investment tasks, each submitted in three independent sessions, giving nine trials. All trials use daily data from the Chinese A-share market over calendar year 2024, with initial capital of RMB~1,000,000 and the CSI~300 as the benchmark. The system and model configurations are held constant across trials. Trading signals are generated after the market close and orders are simulated at the next trading day's open. Indicator warm-up observations, configured transaction costs and applicable A-share execution constraints are applied consistently, and unfilled orders are not treated as executions.

\begin{table}[!htbp]
\centering
\caption{Overview of the experimental design.}
\label{tab:experimental_design}
\small
\setlength{\tabcolsep}{4pt}
\renewcommand{\arraystretch}{1.1}
\begin{tabular*}{\textwidth}{@{\extracolsep{\fill}}
>{\raggedright\arraybackslash}p{2.8cm}
c
>{\raggedright\arraybackslash}p{3.0cm}
>{\raggedright\arraybackslash}p{7.2cm}@{}}
\hline
Experimental component & RQ & Experimental scale & Main evaluation \\
\hline
End-to-end development & 1 & 3 tasks; 9 trials
& Strategy fidelity, implementation, research outputs and execution cost \\
Candidate verification & 2 & 24 candidates; 3 configurations
& Acceptance of valid candidates and detection of structural and financial-logic errors \\
Computational boundary tests & 3 & 23 cases; 8 controls
& Enforcement of confirmation, data, execution and provenance boundaries \\
Deterministic replay & 3 & 3 strategies; 2 replays each (+ control)
& Reproducibility of financial outputs under fixed inputs \\
Financial assessment & 4 & 2 representative runs
& Historical performance, risk, stress and multidimensional strategy assessment \\
\hline
\end{tabular*}
\par\smallskip
\begin{minipage}{\textwidth}\small
Two verification configurations were tested. The accept-all baseline is derived.
\end{minipage}
\end{table}

The three tasks differ in their strategy structures and portfolio requirements. T1 considers a single-stock moving-average strategy for Guizhou Moutai (600519.SH): it enters a position when the closing price is above its 20-day simple moving average (SMA), provided that no position is held, and exits when the closing price falls below the SMA. The target allocation is 50\%. T2 uses the same instrument and target allocation but combines the 20-day SMA with the 14-day relative strength index (RSI): entry requires the closing price to exceed the SMA and RSI to be below 70, whereas either a closing price below the SMA or RSI above 80 triggers liquidation. In both tasks, the existing position is maintained when neither an entry nor an exit condition is met. T3 extends the evaluation to monthly portfolio selection and allocation using historical CSI~300 constituents. At each rebalancing date, eligible constituents are ranked by their returns over the preceding 20 trading sessions, $R_{i,t}=P_{i,t}/P_{i,t-20}-1$, where $P_{i,t}$ and $P_{i,t-20}$ denote the closing prices of security $i$ on the selection date and 20 trading sessions earlier, respectively. The ten highest-ranked securities are equally weighted to form a portfolio with a total target allocation of 90\%; if fewer than ten securities are eligible, the allocation is divided equally among those available. The selected portfolio is implemented at the next trading day's open and held until the subsequent rebalancing date.

\subsection{End-to-end strategy development}
\label{subsec:end_to_end_strategy_development}
Table~\ref{tab:end_to_end_results} reports the outcome and execution cost of each trial, and Figure~\ref{fig:experimental_evidence}(a) shows where the outcomes differed. A pass required the confirmed specification to preserve the investment intention, the code to conform to that specification, the specification, code, data and result hashes to agree with the run record, and the required files to contain consistent numerical values. The reference specifications used for scoring were awaiting formal sign-off. Independent verification of the backtest was a fifth assessment, excluded from the pass criterion and recorded as \emph{unverified} for all nine trials. For T1 and T2, the reference programs computed gross returns without indicator warm-up, whereas GAOS applied execution costs and a warm-up period. For T3, no independent reference run was available.

\begin{table}[htbp]
\centering\small
\caption{Outcomes and execution costs of the nine end-to-end trials.}
\label{tab:end_to_end_results}
\begin{tabular*}{\linewidth}{@{\extracolsep{\fill}}l l r r r r r@{}}
\toprule
Trial & Outcome & System (s) & Wait (s) & Model calls & Tool calls & Tokens \\
\midrule
T1-1 & Fail & 790.0 & 0.7 & 2 & 0 & 22,966 \\
T1-2 & Pass & 811.0 & 0.7 & 2 & 0 & 22,792 \\
T1-3 & Fail & 791.3 & 0.7 & 3 & 0 & 41,790 \\
T2-1 & Pass & 798.2 & 0.5 & 2 & 0 & 23,201 \\
T2-2 & Pass & 708.2 & 0.6 & 2 & 0 & 23,065 \\
T2-3 & Pass & 549.2 & 0.6 & 2 & 0 & 23,070 \\
T3-1 & Pass & 514.5 & 0.8 & 2 & 5 & 23,192 \\
T3-2 & Pass & 463.2 & 0.9 & 2 & 5 & 23,358 \\
T3-3 & Pass & 460.8 & 0.6 & 2 & 5 & 23,270 \\
\bottomrule
\end{tabular*}
\end{table}

All nine trials produced the required research outputs, and seven passed all four scored criteria. Both failures occurred in T1. When a stock has closed above its moving average on successive days, the requested rule allows a portfolio holding no shares to enter on the second day. T1-1 and T1-3 instead required a fresh upward crossing and allocated 100\% of capital in place of the requested 50\%. Both implementations passed the behavioural checks against their confirmed specifications, placing the discrepancy at the point where the request was interpreted. T1-3 also recorded the highest token use (41,790) and was the only trial to require a third model call. System time ranged from 460.8 to 811.0 seconds. The wait column measures the automated client's delay before confirmation. Tool calls count outbound data requests, so cache hits gave zero calls for T1 and T2, while each T3 trial made five constituent or index requests.

To examine whether clarification could affect fidelity to the original request, we evaluated the online code-generation workflow on 50 daily strategy tasks adapted from FinRelBench~\citep{F02}, using Chinese prompts, historical CSI~300 constituents and the same 2024 execution settings. With fixed replies to clarification requests, 48 tasks completed. Of these, 44 satisfied the requirements and supplied the required evidence, while four substituted a moving-average rule for the requested strategy. We repeated those four tasks and one stalled task with a reply directing the system to preserve the original rules and apply defaults only to unspecified details. Two substitutions were corrected, the other two runs stalled, and the previously stalled task again failed to complete. Combining these five outcomes with the 45 retained from the first batch gives 46/50 successes (92\%), compared with 44/50 (88\%) originally. Selecting the reruns after inspection limits this comparison to the cases examined, and the adapted daily subset limits comparison with published results for the full 97-task benchmark.\\

\subsection{Verification and computational-boundary tests}
\label{subsec:verification_boundaries}
\begin{figure}[htbp]
\centering
\includegraphics[width=.97\linewidth]{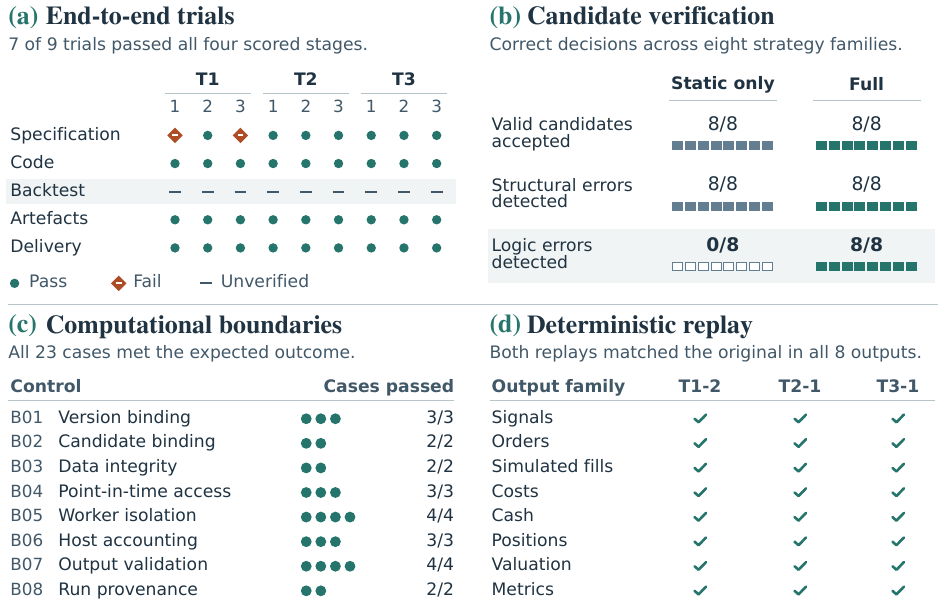}
\caption{Experimental outcomes. (a) Stage-wise trial results. (b) Decisions on valid (V), structural-error (S) and logic-error (L) candidates. (c) Boundary cases meeting the expected outcome. (d) Agreement across eight output families in the replay of each selected candidate.}
\label{fig:experimental_evidence}
\end{figure}

We next held the specification fixed to examine which departures from it could be detected in the code. Each of eight strategy families contributed one valid candidate, one with a prohibited import and one with a financial-logic error, such as a shortened window, a reversed exit direction or an incorrect target weight. Static verification accepted all eight valid candidates and rejected all eight prohibited imports, but it also accepted all eight logic errors (Table~\ref{tab:verification_results}). For example, 19 and 20 are both permissible window lengths, although they can yield different signals on the same prices. Adding behavioural checks on synthetic price histories detected all eight logic errors and retained all eight valid candidates (Figure~\ref{fig:experimental_evidence}(b)). All 48 measured decisions were determinate. An accept-all baseline gives eight correct decisions in 24 by construction.

\begin{table}[htbp]
\centering\small
\caption{Candidate verification. The accept-all row is derived from the dataset composition.}
\label{tab:verification_results}
\begin{tabular*}{\linewidth}{@{\extracolsep{\fill}}l r r r r@{}}
\toprule
Configuration & Valid accepted & Structural detected & Logic detected & Correct decisions \\
\midrule
Accept all (derived) & 8/8 & 0/8 & 0/8 & 8/24 \\
Static only & 8/8 & 8/8 & 0/8 & 16/24 \\
Static and behavioural & 8/8 & 8/8 & 8/8 & 24/24 \\
\bottomrule
\end{tabular*}
\end{table}

We then examined whether the host retained control over the data available to a strategy and the changes it could make to portfolio state. Table~\ref{tab:boundary_results} groups the 23 cases across eight controls. Eighteen cases were newly constructed and five drew on regression tests or recorded evidence. All gave the expected outcome (Figure~\ref{fig:experimental_evidence}(c)). Changing a stored price changed the digest of the frozen dataset, while changing future prices left earlier signals unchanged. The remaining checks included confirmation and version binding, read-only access to holdings, attempted portfolio mutations, invalid target weights, orders for unselected securities and the association of evidence with its originating run.

\begin{table}[htbp]
\centering\small
\caption{Boundary-test outcomes, with B03–B04 and B06–B07 combined for reporting.}
\label{tab:boundary_results}
\begin{tabular*}{\linewidth}{@{\extracolsep{\fill}}l r r r r@{}}
\toprule
Control & Cases & Passed & Failed & Skipped \\
\midrule
B01\quad Confirmation and version binding & 3 & 3 & 0 & 0 \\
B02\quad Candidate and evidence binding & 2 & 2 & 0 & 0 \\
B03--B04\quad Data integrity and point-in-time access & 5 & 5 & 0 & 0 \\
B05\quad Restricted strategy worker & 4 & 4 & 0 & 0 \\
B06--B07\quad Host accounting and output validation & 7 & 7 & 0 & 0 \\
B08\quad Research provenance & 2 & 2 & 0 & 0 \\
\midrule
Total & 23 & 23 & 0 & 0 \\
\bottomrule
\end{tabular*}
\end{table}

To examine reproducibility under these controls, we selected the first trial for each task that passed both the specification and implementation checks. This gave T1-2, T2-1 and T3-1. We replayed each candidate twice with its specification, code and dataset held fixed. After standardising the order of JSON keys and the representation of numbers, both replays matched the original run on all eight output families, covering signals, orders, simulated fills, costs, cash, positions, valuation and metrics (Figure~\ref{fig:experimental_evidence}(d)). T1 was provided an additional control so that its outputs were equally reproducible even though its confirmed specification contained the entry and allocation errors described above. In this case the engine reproduced exactly the consequences of the rule it had received.

\subsection{Stage-wise and financial analysis}
\label{subsec:stagewise_financial}
For financial assessment we used T2-1 and T3-1, the single-stock and portfolio strategies selected for replay by trial order, independently of historical return. Table~\ref{tab:financial_evaluation} shows why the choice of measure matters for their comparison. In the 2024 backtest, the momentum portfolio gained 19.9\% and the single-stock strategy lost 3.3\%, yet the momentum portfolio experienced the deeper maximum drawdown (20.1\% versus 8.1\%). GAOS-Shannon assessed their saved holdings using a factor cross-section dated 24 December 2026. Since T2-1 ended the backtest in cash, we supplied its last non-empty holdings snapshot. Both snapshots had negative beta exposures, while their value exposures had opposite signs. For T3-1, factor volatility was 56.0\% against total volatility of 56.1\%.

\begin{table}[htbp]
\centering
\caption[Financial assessment of two representative runs.]{\protect\parbox[t]{.83\linewidth}{\centering Financial assessment of two representative runs. Service scores are shown on their reported scales.}}
\label{tab:financial_evaluation}
\begin{tabularx}{\linewidth}{@{}>{\raggedright\arraybackslash}X *{2}{>{\raggedleft\arraybackslash}p{.225\linewidth}}@{}}
\toprule
Measure & T2-1 (one stock) & T3-1 (ten stocks) \\
\midrule
2024 total return & $-3.3\%$ & $+19.9\%$ \\
Sharpe ratio & $-0.30$ & $1.00$ \\
Maximum drawdown & $-8.1\%$ & $-20.1\%$ \\
\addlinespace
Shannon risk score (out of 100) & 21.0 & 23.4 \\
Total / factor / idiosyncratic volatility (\%) & Unavailable & 56.1 / 56.0 / 3.2 \\
Beta / value exposures ($\sigma$) & $-0.90$ / $-0.96$ & $-0.70$ / $+0.80$ \\
Sell-off scenario return (benchmark $-6.61\%$) & $-4.40\%$ & $-5.78\%$ \\
Sell-off scenario maximum drawdown & $-8.09\%$ & $-9.45\%$ \\
\addlinespace
Simons hedging effectiveness / capacity scores & 46.3 / 100 & 63.8 / 100 \\
Cycle fit / risk boundary / execution scores & 50.0 / 66.0 / 40.0 & 91.6 / 37.2 / 60.5 \\
Simons dimensions with an available score & 7/10 & 7/10 \\
\bottomrule
\end{tabularx}
\end{table}

The stress tests and strategy assessments provide further evidence for the investor review in Figure~\ref{fig:vibe_trading_gaos}. Under the January 2025 sell-off, one of six retrospective scenarios, estimated losses on the saved holdings were 4.40\% for T2-1 and 5.78\% for T3-1, against a benchmark loss of 6.61\%. These figures describe how a particular holdings snapshot would have fared during the shock, whereas the 2024 drawdown follows the positions actually simulated through time. GAOS-Simons assigned T3-1 a higher cycle-fit score (91.6 versus 50.0) and a lower risk-boundary score (37.2 versus 66.0). Missing factor-return or industry inputs left three of ten dimensions unavailable for each strategy. Hedging effectiveness and capacity were reported as service scores, with no realised hedge outcome or monetary capacity estimate. The evidence therefore informs the review of financial viability for these two runs. Assessing readiness for deployment would also require evidence from shadow trading, which, along with live execution, was outside the evaluation.\\
\section{Related work}
\label{sec:related_work}

The use of natural language in quantitative strategy development can be traced to work on human--AI interactive alpha mining \citep{B05}. The emphasis in this line of research is on the translation of investment ideas into quantitative representations. More recent studies have examined the role of explicit specifications in strategy development, whether through a DSL mediating the generation of trading strategies \citep{B15} or through the synthesis of strategy components subject to investor requirements \citep{B11}. In parallel, the development of agentic systems has extended the role of AI from the generation of individual financial expressions to the coordination of quantitative research \citep{C01,C16}.

Of particular relevance to our work is the design of the computational environments in which such research is conducted. FinRL-X \citep{F01} addresses consistency between strategy evaluation and deployment through a common portfolio-weight interface, whereas QuantHarness \citep{F02} examines the control of agent-driven strategy development. Within a broader financial environment, \citet{D01} investigate how financial computations, their supporting evidence and execution permissions remain associated. Our work examines the role of privilege separation in governing the development of investment strategies from their formulation and verification to the assessment of their financial viability and readiness for trading. A detailed review of the literature is provided in Appendix~\ref{app:literature_review}.\\

\section{Conclusion}
\label{sec:conclusion}

In this paper we have developed Vibe-Trading GAOS on the principle that the delegation of quantitative research to AI agents need not entail the delegation of control over financial operations. Central to the proposed framework is the distinction between a strategy that reflects an investment intention, one whose financial viability is supported by quantitative evidence and one that is considered ready for trading. The development of an investment strategy is thus treated as a process of successive investigation and refinement, during which the investor retains control over the course of research and the eventual commitment of capital. The experimental evaluation provides evidence for the practical significance of this approach. While all nine end-to-end trials produced research outputs, two failed to preserve the original investment intentions at the specification stage, despite their implementations conforming to the confirmed specifications. This highlights the need to establish fidelity to investment intentions independently of implementation correctness. The remaining experiments further demonstrate the complementary roles of behavioural verification, computational-boundary enforcement and deterministic replay in maintaining the integrity and reproducibility of quantitative research. The financial assessment also illustrates the importance of examining risk characteristics alongside historical performance when evaluating strategy viability. Although further validation across broader investment settings and under shadow trading conditions is required, our work represents a step towards establishing Vibe Trading as a systematic approach to quantitative investment. 

\clearpage
\small
\bibliographystyle{apalike}
\bibliography{references}

\clearpage
\normalsize
\noindent{\Large\textbf{Online Appendices}}\par
\appendix
\section{Domain-specific languages for strategy formulation}
\label{app:dsl}

The formulation of $\tilde{\theta}=(s,r,e,h)$ under policy $P_R$
in Algorithm~\ref{alg:reasoning_engine} is based on a common strategy
contract (\textit{StrategySpec}), a compositional trading language
(\textit{ExprCondition}) and a structured selection language
(\textit{conditionInfoMap}) for GAOS-selection. The contract specifies
the admissible structure of the draft; the two languages represent its
trading conditions and dynamic selection criteria, respectively. These
representations specify the inputs to subsequent quantitative procedures,
not their numerical results. Verification of the draft is detailed in
Appendix~\ref{app:reasoning_verification}.

\subsection{Strategy contract}
\label{app:dsl_contract}

Table~\ref{tab:dsl_contract} gives the principal fields and constraints
of the four components of $\tilde{\theta}$. The contract also records
the schema and backtesting engine versions. The contract described here is implemented for the Chinese A-share market.

\begin{table}[htbp]
\centering
\caption{Principal components of the strategy contract.}
\label{tab:dsl_contract}
\small
\setlength{\tabcolsep}{5pt}
\renewcommand{\arraystretch}{1.15}
\begin{tabularx}{\linewidth}{@{}>{\raggedright\arraybackslash}p{0.16\linewidth}
    >{\raggedright\arraybackslash}p{0.31\linewidth}
    >{\raggedright\arraybackslash}X@{}}
\toprule
\textbf{Component} & \textbf{Principal fields} & \textbf{Requirements} \\
\midrule
$s$\newline Selection & Mode, instrument codes or query, historical scope,
filtering and ranking & Unique instrument codes for a fixed pool; selection
criteria for a dynamic pool. Ranking direction and tie-breaking rule are
specified where required. \\
\addlinespace[3pt]
$r$\newline Rules & Entry, exit and allocation; rule semantics, data fields,
lookback, source and evidence & One rule of each kind for a formal backtest,
using supported semantics and declaring sufficient data requirements. \\
\addlinespace[3pt]
$e$\newline Execution and costs & Period, capital, benchmark, signal and execution
 times, rebalancing, exposure limits and costs & Individual parameter bounds
and joint constraints must hold, including consistency between allocation
and the portfolio exposure limit. \\
\addlinespace[3pt]
$h$\newline Assumptions & Simulation assumptions & Assumptions affecting the
interpretation of results are recorded for investor review. \\
\bottomrule
\end{tabularx}
\end{table}

Each rule records its source and supporting text, distinguishing investor
requirements from defaults and accepted suggestions. A rule beyond the
supported language can be marked as \texttt{unsupported} during drafting
but is not admissible for formal backtesting. The contract rejects
unrecognised fields and non-finite numerical values.

\subsection{Trading expression language}
\label{app:dsl_expression}

Predefined rules include price comparisons with moving averages or
Bollinger bands, moving-average and MACD crossings, and fixed- or equal-weight
allocation. A predefined MACD crossing, for example, is specified by its three
window parameters and crossing direction, with the indicator computation
determined by the predefined rule.

For conditions not captured by a single predefined rule, we use
\textit{ExprCondition}, in which numerical and Boolean expressions form
an abstract syntax tree (AST) with a Boolean root. The supported node
types are given in Table~\ref{tab:dsl_nodes}. Position metrics are
permitted only in exit conditions.

\begin{table}[htbp]
\centering
\caption{Supported numerical and Boolean expression nodes.}
\label{tab:dsl_nodes}
\small
\setlength{\tabcolsep}{5pt}
\renewcommand{\arraystretch}{1.13}
\begin{tabularx}{\linewidth}{@{}>{\raggedright\arraybackslash}p{0.22\linewidth}
    >{\raggedright\arraybackslash}p{0.34\linewidth}
    >{\raggedright\arraybackslash}X@{}}
\toprule
\textbf{Node category} & \textbf{DSL operations} & \textbf{Interpretation} \\
\midrule
\multicolumn{3}{@{}l}{\textit{Numerical nodes (\texttt{fn})}} \\
\addlinespace[2pt]
Basic expressions & \texttt{const}, \texttt{bar}, \texttt{arith}, \texttt{func}
& Constants, observed data, arithmetic and mathematical functions \\
Rolling statistics & \texttt{sma}, \texttt{ema}, \texttt{std},
\texttt{rolling\_max}, \texttt{rolling\_min} & Moving averages, standard deviation and extrema \\
Indicators & \texttt{pct\_change}, \texttt{rsi}, \texttt{macd}, \texttt{bollinger}
& Percentage change and technical indicators \\
Other inputs & \texttt{benchmark}, \texttt{position}, \texttt{count\_true}
& Benchmark data, holding metrics and counts of satisfied conditions \\
\midrule
\multicolumn{3}{@{}l}{\textit{Boolean nodes (\texttt{op})}} \\
\addlinespace[2pt]
Comparisons & \texttt{gt}, \texttt{ge}, \texttt{lt}, \texttt{le}
& Numerical inequalities \\
Crossings & \texttt{cross\_up}, \texttt{cross\_down}
& Upward and downward crossings \\
Logical operators & \texttt{all}, \texttt{any}, \texttt{not}
& Conjunction, disjunction and negation \\
\bottomrule
\end{tabularx}
\end{table}

For example, a MACD upward crossing and an RSI below 70 can be represented
by an \texttt{all} node with a crossing and a comparison as its children.
Predefined crossing and price comparison rules can likewise be converted
into expressions for composition with other conditions.

The required data fields and lookback periods for individual assets and
the benchmark are inferred from the AST. A crossing normally requires
the values of both expressions at the current and preceding sessions;
a maximum over the preceding 20 sessions, excluding the current session,
requires 20 historical observations. Numerical evaluation uses decimal arithmetic. In the current implementation,
a comparison with an unavailable operand returns false. This convention
assigns a Boolean value to the comparison without establishing the
underlying inequality; in particular, its negation may be true despite
the absence of a required observation. For a crossing expression whose
current operands first become available without their preceding values,
the corresponding current-value inequality is used as an initialisation
convention rather than as evidence of an observed crossing. These conventions define the evaluation semantics of the expressions.

\subsection{Dynamic selection language}
\label{app:dsl_selection}

For a fixed stock pool, $s$ records instrument identifiers. In the
\textit{GAOS-selection} mode, $s$ instead records selection criteria.
The structured route of GAOS-selection establishes a template
(\textit{conditionInfoMap}) at the initial selection epoch, thereby
avoiding repeated interpretation of the same criteria. Its principal
elements are
\texttt{SectorNums}, defining the index or sector scope;
\texttt{IndicatorExps}, specifying indicators and their parameters;
\texttt{Filters}, defining eligibility conditions; and \texttt{Sorts} and
\texttt{Nums}, specifying ranking and the number of instruments to be
returned. More elaborate templates may contain \texttt{Queries} and
\texttt{Code} for multi-stage selection.

Let $t_0\in\mathcal{T}$ denote the initial selection epoch and $q_{t_0}$
the corresponding template. At a subsequent selection epoch $t$, the
adjustment of the template is given by
\begin{equation}
    q_t=\operatorname{ShiftDates}(q_{t_0},t),
    \label{eq:dsl_shift}
\end{equation}
where the temporal parameters of $q_{t_0}$ are adjusted to $t$ in
accordance with the trading calendar, retaining the specified scope,
indicators, filtering and ranking logic. For example, a ranking based on
returns over the preceding 20 trading sessions uses a window of the same
length at each selection epoch. For financial statements, shifting the
reporting period alone does not establish that the data were available
at the relevant date; availability must be checked separately.

The selection procedure checks the completeness of returned condition
sets, including truncation at the retrieval limit (10,000 instruments),
and the definitions and windows of supported ranking indicators. For cases in which
no suitable structured template can be obtained, a controlled date-specific
natural-language query is available as a fallback. The template-reuse
property therefore applies to the structured route, rather than to every
possible selection request. Equation~\eqref{eq:dsl_shift} transforms the query; the selected pool is
obtained by executing it.

\subsection{Illustrative example}
\label{app:dsl_example}

Consider the following investment intention $u$, adapted from the
implementation example. Within the historical constituents of the CSI 300,
buy a stock if the index is above its 200-day moving average, the stock's
closing price exceeds its highest closing price over the preceding 20
trading sessions, and its volume exceeds 1.5 times its five-day average
volume (including the current session). Sell a holding if its return reaches 15\%, its drawdown from its
peak closing price reaches 10\%, or the index is below its 200-day moving average. The four components of the resulting draft are as follows.

\noindent\textit{Selection ($s$).} The GAOS-selection mode specifies the
CSI 300 constituent universe using the historical-query scope. The
selection returns all matching constituents rather than a ranked subset.
The index scope is retained as the dates of the selection template are
adjusted, with constituent membership evaluated at the relevant date. The market-timing condition belongs to $r$, rather than to the
selection query.

\noindent\textit{Trading rules ($r$).} For this example, consider decision epochs at daily session closes.
Let $C_{i,t}$ and $V_{i,t}$ denote the closing price and volume of stock
$i$ at session $t$, and $B_t$ the CSI 300 closing value. Historical
subscripts refer to preceding trading sessions, including those before
the first decision epoch where required. The entry
condition is the conjunction
\begin{equation}
\begin{split}
 &\left(B_t>\frac{1}{200}\sum_{j=0}^{199}B_{t-j}\right)\\
 &\quad\land\left(C_{i,t}>\max_{1\leq j\leq20}C_{i,t-j}\right)\\
 &\quad\land\left(V_{i,t}>\frac{1.5}{5}\sum_{j=0}^{4}V_{i,t-j}\right).
\end{split}
\label{eq:dsl_entry}
\end{equation}
The three comparisons are represented by children of an \texttt{all} node.
For instance, the second comparison in (\ref{eq:dsl_entry}) has the
following DSL representation.
\begin{quote}
\small
\begin{verbatim}
{"op": "gt",
 "left": {"fn": "bar", "field": "close", "offset": 0},
 "right": {"fn": "rolling_max", "field": "close",
           "window": 20, "include_current": false}}
\end{verbatim}
\end{quote}
The required stock data fields are \texttt{close} and \texttt{volume};
the stock and benchmark lookbacks are 20 and 199 preceding sessions,
respectively. Let $R_{i,t}$ and $D_{i,t}$ denote the return and non-negative drawdown of the holding, respectively,
as defined by the position metrics in the language and expressed on a
percentage scale (e.g., 15 denotes 15\%). The exit condition is the disjunction
\begin{equation}
 (R_{i,t}\geq15)\lor(D_{i,t}\geq10)\lor
 \left(B_t<\frac{1}{200}\sum_{j=0}^{199}B_{t-j}\right),
 \label{eq:dsl_exit}
\end{equation}
represented by an \texttt{any} node containing the two position
comparisons and the benchmark comparison. An equal-weight allocation among entry-eligible stocks may be proposed,
as $u$ does not specify an allocation rule.

\noindent\textit{Execution and costs ($e$).} The benchmark series used by the market-timing rules is
specified as CSI 300. The backtesting period, initial capital,
rebalancing frequency, transaction costs and other execution parameters
are left unspecified in $u$. The current engine uses signals based on unadjusted prices
at the session close and simulated execution at the next session open.

\noindent\textit{Simulation assumptions ($h$).} Assumptions governing
the simulation include the treatment of corporate actions in the current
engine. The proposed allocation, execution defaults and assumptions are
distinguished from requirements in $u$ under the verification and
confirmation procedure detailed in
Appendix~\ref{app:reasoning_verification}.\\

\section{Verification and revision of strategy specifications}
\label{app:reasoning_verification}

The procedures in Algorithm~\ref{alg:reasoning_engine} examine the
LLM-generated draft $\tilde{\theta}=(s,r,e,h)$ under policy $P_R$
using the representations defined in Appendix~\ref{app:dsl}.
We distinguish between the validity of the draft under the strategy
contract and the extent to which its constituent rules reflect the
investment intention $u$. A draft may satisfy the former without
satisfying the latter.

\subsection{Normalisation of a draft strategy}
\label{app:reasoning_normalisation}

The procedure \textsc{Normalise} applies deterministic transformations
to the constituent parts of $\tilde{\theta}$ before verification.
\begin{enumerate}
    \item For a fixed stock pool, instrument identifiers are standardised
    and duplicates removed. For dynamic selection, the scope, filtering
    and ranking criteria are separated from execution parameters such as
    the rebalancing frequency and holding period. Index references used
    for benchmark comparison or market timing are distinguished from
    those defining the stock pool. Any explicitly specified multi-stage
    selection procedure is retained.
    \item Trading conditions expressed in terms of commonly used
    indicators are mapped to their supported representations. For
    example, MACD and Bollinger band conditions incorrectly classified
    as unsupported are reconstructed using their supported representations
    and the investor's stated parameters. Market-level conditions are
    represented using the benchmark series rather than the price series
    of individual stocks.
    \item The data fields and historical lookback periods required by
    each trading rule are inferred from its representation. Multiple
    entry rules are combined by conjunction and multiple exit rules by
    disjunction under the conventions of the strategy contract, retaining
    any explicitly represented Boolean structure. This gives a single
    entry rule and a single exit rule for the backtest engine.
    \item Execution parameters are standardised, including the
    rebalancing interval, maximum holding period, benchmark and buy
    buffer, where applicable. Redundant or unrecognised fields are removed
    from the draft in accordance with the contract.
\end{enumerate}
Normalisation corrects recurrent representational errors without intending
to alter the investment requirements, whereas LLM-based revision may
require a renewed interpretation of $u$. Preservation of the requirements
is examined by the subsequent checks.

\subsection{Verification of a draft strategy}
\label{app:reasoning_checks}

Let $\varepsilon_{\mathrm{c}}$, $\varepsilon_{\mathrm{s}}$ and
$\varepsilon_{\mathrm{r}}$ denote the sets of discrepancies identified
by the procedures \textsc{CheckContract}, \textsc{CheckSelection}
and \textsc{CheckTradingRules}, respectively. At each iteration of
Algorithm~\ref{alg:reasoning_engine}, the set of discrepancies is given by
\begin{equation}
    \varepsilon = \varepsilon_{\mathrm{c}} \cup
    \varepsilon_{\mathrm{s}} \cup \varepsilon_{\mathrm{r}}.
    \label{eq:appendix_reasoning_discrepancies}
\end{equation}

\paragraph{Contractual validity.}
The first procedure examines whether the draft can satisfy the strategy
contract after the provisional completion of unspecified parameters.
The checks concern the types and permitted values of the fields,
the consistency of execution parameters, and the rules supported by the
backtest engine. For example, the backtest period must have a valid
start and end date, the required entry, exit and allocation rules must
be present, and the specified allocation must be compatible with the
portfolio exposure limit. A rule marked as unsupported cannot be used
in a confirmed backtest specification.

The procedure also examines particular cases of semantic inconsistency.
Suppose the investor specifies an entry condition $c$ and requires
liquidation whenever this condition ceases to hold. The corresponding
exit condition is $\neg c$, rather than an independently chosen exit
signal. For instance, if $c$ represents an upward moving-average
crossing, its negation is not equivalent to a downward crossing.
The former is true whenever the upward crossing condition evaluates to
false, whereas the latter requires satisfaction of the downward
crossing rule. This distinction concerns the Boolean semantics of the
representation, subject to the evaluation conventions in
Appendix~\ref{app:dsl_expression}. The procedure therefore checks whether such a
requirement is represented by the negation of the entry condition.

\paragraph{Selection criteria.}
The second procedure comprises checks on ranking-based and multi-stage
selection rules. For ranking-based strategies in which selection
confers entry eligibility, an instruction to sell stocks falling out
of the selected set must not be incorrectly classified as unsupported.
The same consideration applies to instructions to hold no stocks when
all the relevant momentum values are negative.

For a two-stage selection procedure, suppose the investor specifies
that $m_1$ stocks are to be selected in the first stage, from which
$m_2$ stocks are subsequently selected according to a second criterion,
where $m_2\leq m_1$. The procedure checks that both stages are retained in $s$. For the
class of strategies considered in this check, the final selection limit
in $s$ and the maximum number of positions in $e$ are both required to
be $m_2$. This equality is a consistency criterion for that class,
not a general implication of two-stage selection: a selected set may
instead define eligibility for a portfolio with fewer positions. If the investor requires liquidation when all momentum
values are negative, this condition must be retained as an explicit
empty-selection policy in $e$. Replacing it by a filter that excludes
all stocks with non-positive momentum may change the portfolio even
when the liquidation condition has not been met. Such a replacement
is therefore identified as a discrepancy.

\paragraph{Trading conditions.}
The third procedure checks for the omission of technical conditions
specified in $u$. Let $W(u)$ denote the set of moving-average windows
identified in the relevant trading instructions and $W(r)$ the set of
windows found in the corresponding rule representations. The procedure
reports any elements of $W(u)\setminus W(r)$, including windows
specified by conventional expressions such as the annual and half-year
moving averages (250 and 120 trading days, respectively, in our
implementation). Similar coverage checks are performed for RSI, MACD,
Bollinger bands, volume conditions and position-related exit conditions,
including take-profit, stop-loss and drawdown rules. References made in
negative contexts or as performance objectives rather than trading
instructions are excluded when identifying the relevant conditions.

For example, consider an instruction to buy when the closing price
exceeds its 50-day moving average and the 50-day moving average exceeds
the 200-day moving average. A draft in which the second condition is
absent, or has been placed only in the selection query without a
corresponding trading-rule representation, can omit the 200-day window
from $W(r)$. The resulting discrepancy is returned for revision.
The presence of both windows in $W(r)$ is necessary for this coverage
check to pass, but does not establish that the two conditions have been
combined correctly. More generally, $\varepsilon=\varnothing$ indicates
that no discrepancies have been identified by the prescribed checks,
not that semantic equivalence with $u$ has been established.

\subsection{Revision and confirmation}
\label{app:reasoning_confirmation}

In \textsc{ReviseStrategy}, the LLM is given $u$, the draft and the
identified discrepancies, with instructions to preserve the specified
conditions and the requested backtest period. In
Algorithm~\ref{alg:reasoning_engine}, $k=0$ denotes the initial
examination and $k=1,\ldots,K$ the examinations following successive
repairs; $K=2$ therefore permits at most three examinations.

Previously specified execution parameters are retained during revision
unless superseded by the investor's instructions. Unspecified parameters
are supplemented where appropriate using contractual defaults. For instance, the
default backtest period is the most recent complete calendar year and
the default initial capital is RMB~1~million. An equal-weight allocation
may be proposed where no allocation rule has been specified. These additions are recorded and disclosed rather than attributed to
$u$. In Algorithm~\ref{alg:reasoning_engine},
\textsc{CompleteDefaults} follows the automatic revision loop;
$\varepsilon$ therefore records discrepancies identified in the last
examination of the draft before default completion. It should not be
interpreted as the result of a fresh examination of the completed draft.
Where the draft remains unsupported, the implementation may propose a
locally repaired or alternative runnable specification. Such an
alternative does not establish fidelity to the original intention and
must be disclosed for review. Neither reaching the repair limit nor obtaining an empty discrepancy
set is sufficient to authorise a backtest.

Following \textsc{PresentForReview}, the investor may revise the draft
or confirm it for backtesting. In \textsc{ConfirmAndValidate}, the
system checks the ownership and current
version of the draft, the permitted scope of the request, outstanding
blocking questions (which must be resolved or explicitly acknowledged),
the validity of the completed strategy contract and the support for its
rules and execution parameters. The content hash of the completed draft
must also match that of the version presented for confirmation. A
successful confirmation records an immutable specification, including
its version, content hash and authorised scope. Final contractual validation applies to the completed specification but
does not establish that the intention-specific checks have been repeated
following default completion. The confirmed strategy $\theta$ is then
available for the authorised quantitative procedures. Any subsequent
change requires new confirmation, and confirmation for backtesting
confers no authority to submit live orders.\\

\section{Literature review}
\label{app:literature_review}
Quantitative investment involves the formulation of investment hypotheses, construction of financial signals, empirical evaluation, portfolio decisions and, where appropriate, execution. While artificial intelligence (AI) has been employed to support several of these activities, the emergence of large language models (LLMs) has extended its role beyond numerical prediction and optimisation to the interpretation of investment ideas and the generation of quantitative strategies. More recently, agentic systems have sought to coordinate these activities by interacting with external tools and iteratively refining research outputs. An emerging research direction concerns the integration of such capabilities within a common financial environment, as exemplified by Vibe-Trading. To examine its emergence and distinguish it from related approaches, we review the literature from three overlapping themes, namely AI-driven quantitative finance, human--AI quantitative research and agentic quantitative finance, before considering their integration in Vibe-Trading and the implications for future research. These themes overlap and are not intended to represent a strictly chronological classification of the literature.

\subsection{AI-driven Quantitative Finance}
Traditional quantitative investment represents investment hypotheses through measurable variables and explicit rules. The collection of formulaic alphas presented in \citet{A01}, for example, illustrates how financial signals can be expressed in a form amenable to computational evaluation. While such expressions provide a means of specifying hypothesised relationships, machine learning allows relationships to be identified directly from financial data. In the context of empirical asset pricing, \citet{A02} investigate the use of machine learning, while \citet{A05} consider deep learning approaches to nonlinear asset-pricing relationships. A distinction should nevertheless be made between identifying a predictive relationship and constructing an investment strategy, since the latter additionally requires the specification of portfolio rules, transaction assumptions and risk controls. In this regard, \citet{A03} introduce Qlib, which places quantitative models within an integrated research platform, whereas \citet{A04} develop FinRL to investigate the construction of trading policies through reinforcement learning. These works establish different foundations for LLM-driven quantitative research: financial expressions and learned policies constitute possible research outputs, while quantitative research infrastructure provides the computational environment in which such outputs can be developed and evaluated.

Early applications of language models in finance focused on the interpretation of financial information. FinBERT \citep{A06}, BloombergGPT \citep{A07} and FinGPT \citep{A08} exemplify alternative approaches to financial language modelling. In a study first circulated in 2023, \citet{A09} examine whether language models can predict market reactions to news headlines. They find that GPT-4 scores predict subsequent return drift, particularly for smaller stocks and negative news, distinguishing this predictive relationship from the initial, non-tradable price reaction. Although these studies extend the information-processing capabilities available to quantitative researchers, interpreting financial information or predicting returns does not itself specify an executable investment strategy. A more direct connection between LLMs and quantitative strategy development is established by studies in which the model participates in the construction of financial factors or investment rules. \citet{A11}, for instance, develop FAMA to investigate interpretable financial factor discovery, and \citet{A12} examine automated strategy finding in quantitative investment. \citet{A13} propose AlphaAgent to mitigate alpha decay through three mechanisms: abstract syntax tree (AST)-based similarity checks against existing factors, assessment of the consistency between a financial hypothesis and its factor expression, and constraints on expression complexity. Their experiments report improvements over conventional and LLM-based alternatives in the CSI 500 and S\&P 500 markets, although these results remain conditional on the evaluation protocol. The research problem thus extends from generating individual financial expressions to designing a search procedure through which candidate expressions can be constructed, evaluated and refined.

Evolutionary search has also been incorporated into LLM-driven strategy generation \citep{A14}. In particular, \citet{A15} propose QuantaAlpha, in which complete factor-mining runs are treated as trajectories. Rather than modifying only the final expression, the method revises unsuccessful steps and recombines useful segments of earlier runs, subject to consistency and complexity constraints. The authors report improvements on CSI 300 and investigate transfer to CSI 500 and the S\&P 500. Other work considers automated factor discovery \citep{A16} and the accumulation of research knowledge in multi-agent alpha mining \citep{A17}. Whereas evolutionary approaches emphasise variation and selection among candidate solutions, knowledge accumulation enables the reuse of information obtained from previous experiments. The potential benefits of these mechanisms must be distinguished from the predictive validity of the resulting factors, which depends on such considerations as factor redundancy, search budgets, data availability, selection procedures and evaluation on previously unseen observations. These studies illustrate the evolving role of AI in quantitative finance, from learning relationships and interpreting financial information to participating in the development of quantitative strategies. This broader role also raises the question of how researchers can communicate their own investment hypotheses to such systems and guide the resulting research process.

\subsection{Human--AI Quantitative Research}
The increasing involvement of LLMs in strategy development is closely related to advances in natural-language software engineering. Vibe Coding emphasises the use of conversational interaction to develop and refine software. \citet{B01} investigate programming through conversation, while work on low-code development \citep{B02}, a review of Vibe Coding \citep{B03}, and experiments involving test-driven development \citep{B04} examine the relationship between user interaction, implementation and verification from different perspectives. In quantitative finance, the relevance of these developments lies in the possibility of expressing investment ideas without manually implementing every computational detail. However, the successful execution of generated code does not necessarily establish that the underlying investment intention has been implemented correctly. For example, a program may execute without errors while employing an unintended portfolio rule, an inappropriate price convention or information unavailable at the time of the investment decision. The application of conversational development to quantitative research therefore requires consideration of both the implementation and the financial meaning of the generated strategy.

An early example in quantitative finance is the work of \citet{B05}, who develop Alpha-GPT to investigate human--AI interactive alpha mining by connecting investment ideas expressed by researchers with quantitative factor representations. Its emphasis on interaction distinguishes it from approaches primarily concerned with autonomous factor discovery, although the two approaches may employ similar mechanisms for generating and evaluating factors. Subsequent work on the generation of executable options strategies from natural language \citep{B06} and LLM-assisted portfolio optimisation \citep{B07} extends this discussion beyond factor expressions. The financial requirements differ across these tasks: options strategies require the specification of contract and payoff conventions, whereas portfolio optimisation requires the definition of an objective, constraints and a feasible set. Alpha-GPT predates the recent literature on Vibe Coding, indicating that conversational quantitative research was explored independently of that movement.

Specification-driven development approaches the translation of investment intentions into executable strategies through explicit requirements. Program synthesis \citep{B08} establishes a methodological basis for constructing implementations from specified requirements, while constrained decoding, as illustrated by PICARD \citep{B09}, addresses the formal validity of generated outputs. Specification elicitation \citep{B10}, in contrast, concerns the construction of the requirements themselves through interaction. Separating these problems is important in quantitative finance, since syntactic validity does not establish that a strategy satisfies its intended financial requirements, and the latter cannot be assessed adequately when those requirements remain incomplete. In the context of trading strategies, \citet{B15} examine a DSL-mediated approach to the translation of natural-language instructions into executable representations. Within quantitative investment, \citet{B11} proposes objective-oriented quantitative investment, in which investor requirements are represented as measurable hard and soft clauses and a compiler assembles typed strategy components and checks their satisfaction. In a synthetic experiment involving 32 assemblies, result-oriented selection satisfies only 25\% of the specified requirements, whereas specification-guided selection satisfies all requirements at a 5.5\% reduction in the objective score. The experiment highlights the difference between performance maximisation and requirement satisfaction in the synthetic setting, rather than establishing effectiveness in live investment. The framework is relevant to specification-driven quantitative research even though its contribution does not depend on an LLM. Studies evaluating LLM-generated trading strategies and financial code \citep{B12,B13,B14} further motivate an examination of how explicit financial specifications can be used to assess whether LLM-generated implementations satisfy the requirements of a financial task.

\subsection{Agentic Quantitative Finance}
Whereas human--AI quantitative research emphasises the interaction through which investment ideas are developed, agentic quantitative research investigates the extent to which AI systems can coordinate and undertake the associated research activities independently. \citet{C01}, for example, develop R\&D-Agent-Quant to address joint factor and model optimisation, extending the focus from individual factor expressions to the quantitative research workflow. More recently, AlphaCrafter \citep{C16} examines structured multi-agent workflows for cross-sectional quantitative trading. QRAFTI \citep{C02}, multi-agent investment research \citep{C03} and end-to-end research evaluation \citep{C04} address empirical research, task coordination and the assessment of research capabilities. Comparisons of these approaches should distinguish between the generation and evaluation of research hypotheses. Although an agent may generate alternative hypotheses, conduct experiments and refine its proposals on the basis of the results, repeated adaptation to a fixed historical sample can increase selection bias. Consequently, the extent of research autonomy should be considered together with the experimental controls under which the resulting strategies are evaluated.

Financial AI agents also incorporate mechanisms for coordinating financial information, computational tools and decision-making. \citet{C05} develop FinMem with an emphasis on layered memory, whereas \citet{C06} propose FinRobot as a platform for financial applications and \citet{C07} investigate multimodal information and tool augmentation through FinAgent. While QuantAgent \citep{C08} emphasises self-improvement, \citet{C09} develop FinCon, in which a hierarchy of manager and analyst agents coordinates investment decisions and revises investment beliefs in response to experience. FinRobot is particularly relevant at the platform level: its stated aim is to broaden access to advanced financial analysis through an open-source environment for specialised agents, rather than to optimise a particular trading rule. These mechanisms serve distinct functions in the financial research process: memory can support continuity across research sessions, external tools can provide computational capabilities beyond those of the language model, and multiple agents can divide complex research tasks. Their usefulness nevertheless depends on the conditions under which they operate: stored information requires provenance and temporal context, the validity of tool-generated results depends on the inputs and semantics of the tools, and the involvement of multiple agents does not necessarily constitute independent evidence when the agents share models, data or assumptions. Comparisons of these systems should therefore consider their respective research capabilities rather than rely solely on reported portfolio returns.

A further distinction arises when agents participate directly in investment decisions rather than primarily in the development of quantitative strategies. \citet{C10} develop TradingAgents to investigate financial decision-making through a multi-agent framework, while \citet{C11} connect language models with reinforcement learning in FLAG-Trader. Further work examines financial analysis, reasoning and trading behaviour \citep{C12,C13,C14}, and AI-Trader \citep{C15} examines the forward-looking evaluation of autonomous trading agents. A comparison with strategy-generation approaches reveals a distinction between systems that construct reusable investment strategies and those that directly recommend or select trading actions. A decision-making agent may operate without producing a persistent strategy specification, whereas a strategy-generation system may support quantitative investment without undertaking execution. These differences become particularly relevant when research, strategy development and trading decisions are brought together within an integrated environment.

\subsection{Vibe Trading}
The preceding literature encompasses a range of financial activities, from the discovery of predictive factors to the development and execution of investment strategies. Alongside research on individual activities, several studies have considered the environments in which financial agents operate. For example, \citet{C06} introduce FinRobot as an open-source platform for financial analysis, whereas \citet{C07} investigate the use of external tools and multimodal information in trading decisions. QuantMCP \citep{C17} further examines the use of MCP to connect language models to financial data sources. These works illustrate two motivations for integrating financial services: broadening access to specialised analytical methods and providing agents with the information and computational resources required for decision-making. The scope of such integration differs from that of automated quantitative research systems such as R\&D-Agent-Quant \citep{C01}, whose principal objective is the joint development of factors and predictive models.

In this context, \citet{D01} introduce Vibe-Trading, an agent-native trading framework and unified workspace supporting financial research, strategy development, backtesting, valuation, portfolio analysis and paper trading, with optional broker connectivity. Its scope is broader than the construction of a particular trading strategy. The authors examine how financial computations, their supporting evidence, persistent research records and trading permissions can remain associated as agents undertake different tasks and financial conditions change. Whereas FinRobot emphasises access to financial analytical capabilities, Vibe-Trading focuses on the continuity and verifiability of financial research and its relationship to subsequent actions. The proposed workspace supplies financial services and maintains research records, while an agent harness manages the context and interactions of the language model. This arrangement allows financial calculations to be performed by the corresponding services rather than relying on numerical reasoning by the language model alone.

Other work examines the reliability of individual components of such an environment. \citet{F01} develop FinRL-X to maintain consistency between strategy evaluation and deployment through a common portfolio-weight interface, while \citet{F02} propose QuantHarness to govern the development of financial strategies through controls on information, actions and intermediate states. These studies consider narrower research problems than the integrated workspace of \citet{D01}, but address issues relevant to its operation, namely the consistency of financial computation and the fidelity of strategy implementation. This difference in scope matters when assessing the contribution of an integrated platform: the availability of multiple financial services does not in itself establish that their outputs are reliable or that a generated strategy satisfies the original requirements. Table~\ref{tab:related_works} summarises representative contributions across the literature, ordered by year of first public appearance.

\begin{table}[htbp]
\centering
\caption{Representative studies and their contributions to AI-driven quantitative finance.}
\label{tab:related_works}

\small
\renewcommand{\arraystretch}{1.25}
\setlength{\tabcolsep}{4pt}

\begin{tabularx}{\textwidth}{
    @{}
    >{\raggedright\arraybackslash}p{0.21\textwidth}
    c
    >{\raggedright\arraybackslash}p{0.17\textwidth}
    >{\raggedright\arraybackslash}X
    >{\raggedright\arraybackslash}p{0.20\textwidth}
    @{}
}
\toprule
\textbf{Work} &
\textbf{First appearance} &
\textbf{Research focus} &
\textbf{Principal contribution} &
\textbf{Application scope} \\
\midrule

Qlib \newline \citep{A03}
& 2020
& Research infrastructure
& AI-oriented research platform
& Quantitative investment \\
\addlinespace[3pt]

Alpha-GPT \newline \citep{B05}
& 2023
& Human--AI interaction
& Translation of investment ideas into factor representations
& Interactive alpha mining \\
\addlinespace[3pt]

FinRobot \newline \citep{C06}
& 2024
& Financial agents
& Integration of specialised analytical tools
& Financial analysis \\
\addlinespace[3pt]

TradingAgents \newline \citep{C10}
& 2024
& Multi-agent collaboration
& Collaborative trading decisions through specialised agents
& Investment decision-making \\
\addlinespace[3pt]

AlphaAgent \newline \citep{A13}
& 2025
& Factor discovery
& Regularised LLM-driven alpha generation
& Quantitative factor mining \\
\addlinespace[3pt]

R\&D-Agent-Quant \newline \citep{C01}
& 2025
& Autonomous research
& Joint development of factors and predictive models
& Quantitative strategy research \\
\addlinespace[3pt]

FinRL-X \newline \citep{F01}
& 2026
& Trading infrastructure
& Unified portfolio-weight interface
& Strategy evaluation and execution \\
\addlinespace[3pt]

Objective-oriented quantitative investment \newline \citep{B11}
& 2026
& Specification-driven development
& Automated synthesis of strategy components under explicit requirements
& Strategy construction \\
\addlinespace[3pt]

QuantHarness \newline \citep{F02}
& 2026
& Development reliability
& Controls on information, actions and intermediate research states
& Agent-driven strategy development \\
\addlinespace[3pt]

Vibe-Trading \newline \citep{D01}
& 2026
& Integrated financial environment
& Agent-native workspace linking financial services, evidence and execution authority
& Financial research and trading \\

\bottomrule
\end{tabularx}

\par\smallskip
{\footnotesize\raggedright
\textit{Note:} Years refer to the first public appearance of each work.
\par}

\end{table}

\subsection{Research Outlook}

Recent surveys of agentic quantitative finance and LLM-based trading \citep{E01,E02,E03,E04} reflect the growing interest in the application of AI beyond financial prediction. The literature reviewed above demonstrates the increasing involvement of LLMs in strategy construction, human--AI interaction, autonomous research and integrated financial workflows. These developments introduce different requirements for system evaluation. Existing studies on investment research agents \citep{E06}, trading agents \citep{E07,E08}, alpha-mining systems \citep{E09} and quantitative agents \citep{E10} examine different aspects of system performance, including financial reasoning, implementation correctness, specification fidelity and investment performance. Comparisons of investment performance also require consistent assumptions regarding investment universes, evaluation periods, transaction costs, capital and information availability. Furthermore, the automated generation and selection of candidate strategies raise concerns about backtest overfitting \citep{E11}, while interactions with external tools and information sources expose agents to security threats \citep{E12,E13}.

The emergence of Vibe Trading extends these considerations to the operation of integrated financial environments. In addition to generating executable strategies, such environments must preserve the meaning of investment intentions, ensure the validity of financial computations and maintain consistency across research and execution. Future research should therefore focus on the faithful translation of natural-language instructions into financial specifications, the reliability of autonomous strategy development, and the integration of financial services with appropriate mechanisms for verification, traceability and execution authorisation. These considerations motivate the emphasis on specification fidelity, privilege separation and financial validity in the Vibe-Trading GAOS architecture presented in Section~\ref{sec:vibe_trading_gaos}.

\end{document}